\documentclass[11pt]{article}

\usepackage[preprint]{acl}
\usepackage{times}
\usepackage{latexsym}
\usepackage[T1]{fontenc}
\usepackage[utf8]{inputenc}
\usepackage{microtype}
\usepackage{inconsolata}
\usepackage{amsmath}
\usepackage{amssymb}
\usepackage{amsthm}
\usepackage{booktabs}
\usepackage{graphicx}
\usepackage{xcolor}
\usepackage{enumitem}
\usepackage{xspace}
\usepackage{tikz}
\usetikzlibrary{arrows.meta,calc,positioning}
\usepackage{algorithm}
\usepackage{algpseudocode}

\newtheorem{proposition}{Proposition}
\newtheorem{corollary}{Corollary}
\newcommand{\method}{\textup{\textsc{Assay}}\xspace}
\newcommand{\Yhat}{\widehat Y}
\newcommand{\Fhat}{\widehat F}

\title{Randomized Spot Checks Certify Sparse Attention on Any Prompt Stream}

\author{
Yiming He$^{1}$,
Chenxi Guo$^{1}$,
Kaiwen Zhou$^{2}$,
Jiawen Ma$^{2}$,
Lei Xu$^{1}$\\
$^{1}$School of Computer Science and Technology, Soochow University\\
$^{2}$School of Information Science and Technology, ShanghaiTech University
}

\begin{document}
\maketitle

\begin{abstract}
A risk guarantee for sparse prefill attention usually rests on a calibration
set, and it holds only for prompts exchangeable with that set.  We present
\method, which certifies sparse attention online from randomized spot checks.
Once the mask of a unit, one head on one prefill chunk, is fixed, \method
recomputes a few uniformly sampled query rows exactly and records the fraction
whose output error exceeds a tolerance.  As the only randomness is this sampling, the checks give a time-uniform upper bound on the realized error rate,
valid for any prompt stream and any bounded loss, including output error.  The same checks adapt per-group thresholds, a guard keeps the certified rate
below the target, and each tenant of a shared server can get its own guarantee.
Checking four rows of each 4,096-query chunk costs 0.1\% of dense attention.  On
Llama-3.1-8B-Instruct, \method matches offline conformal calibration on a
stationary stream (82.1 vs.\ 82.0 on RULER-64K, 2.18$\times$ vs.\ 1.99$\times$ speedup) without a calibration set.  On a stream that shifts across
domains and models, its cumulative row-error rate peaks at 4.4\% under a
certificate of at most 4.8\%, while offline and adaptive conformal calibration
reach 7.9\% and 5.8\% against a 5\% target.
\end{abstract}

\section{Introduction}
\label{sec:intro}

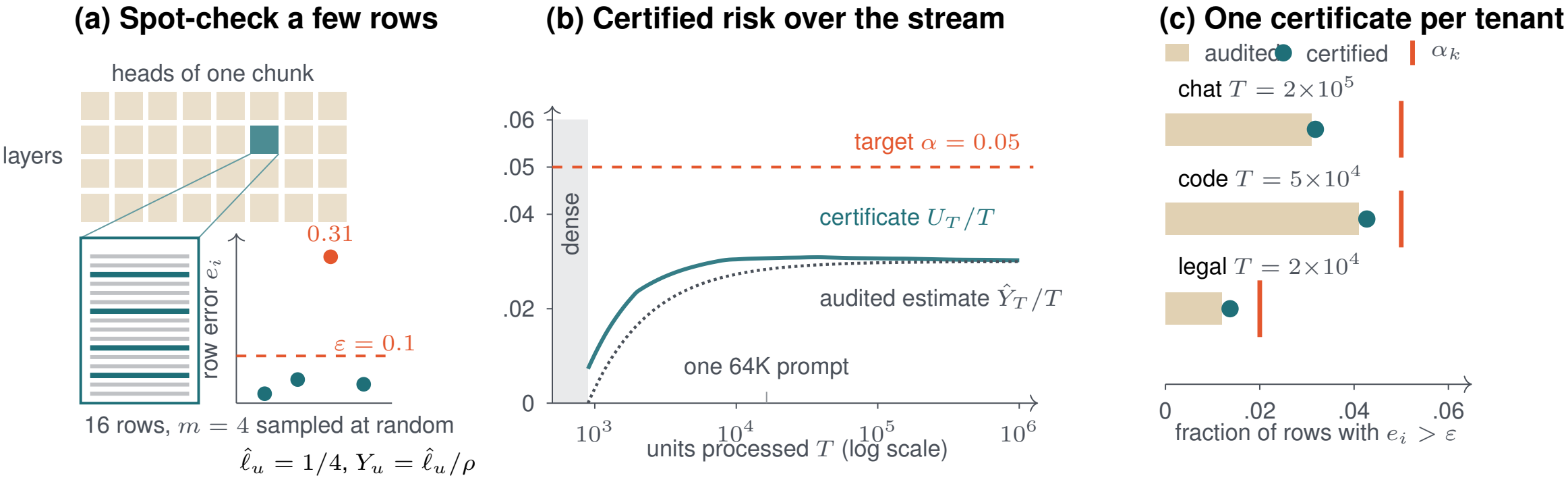
\begin{figure*}[t]
\centering
\resizebox{\textwidth}{!}{\definecolor{aTeal}{HTML}{1F6F78}
\definecolor{aCoral}{HTML}{E4572E}
\definecolor{aSand}{HTML}{D9C5A0}
\definecolor{aSlate}{HTML}{4A5059}
\begin{tikzpicture}[font=\sffamily\small,
  lab/.style={font=\sffamily\scriptsize, text=aSlate},
  ttl/.style={font=\sffamily\bfseries\small, anchor=west}]

\node[ttl] at (-0.2,4.05) {(a) Spot-check a few rows};
\foreach \l in {0,...,3}{
  \foreach \h in {0,...,7}{
    \fill[aSand!55] (\h*0.36,3.0-\l*0.36) rectangle ++(0.3,0.3);
  }}
\fill[aTeal!80] (5*0.36,3.0-1*0.36) rectangle ++(0.3,0.3);
\node[lab, anchor=east] at (-0.05,2.6) {layers};
\node[lab] at (1.4,3.5) {heads of one chunk};
\draw[aTeal!70, thin] (5*0.36,2.64) -- (0.0,1.75);
\draw[aTeal!70, thin] (5*0.36+0.3,2.64) -- (1.25,1.75);
\draw[aTeal, line width=0.8pt] (0,0) rectangle (1.25,1.75);
\foreach \r in {0,...,15}{
  \draw[aSlate!35, line width=1.2pt] (0.1,0.1+\r*0.097) -- (1.15,0.1+\r*0.097);
}
\foreach \r/\e in {13/0.02,9/0.05,5/0.31,2/0.04}{
  \draw[aTeal, line width=1.6pt] (0.1,0.1+\r*0.097) -- (1.15,0.1+\r*0.097);
}
\node[lab, anchor=west] at (-0.1,-0.25) {16 rows, $m=4$ sampled at random};
\draw[aSlate, ->] (1.65,0.0) -- (1.65,1.8);
\draw[aSlate] (1.65,0) -- (3.3,0);
\node[lab, rotate=90] at (1.4,0.9) {row error $e_i$};
\draw[aCoral, dashed, thick] (1.65,0.5) -- (3.3,0.5);
\node[lab, text=aCoral, anchor=west] at (2.55,0.64) {$\varepsilon=0.1$};
\foreach \x/\e/\c in {1.95/0.02/aTeal, 2.3/0.05/aTeal, 2.65/0.31/aCoral, 3.0/0.04/aTeal}{
  \fill[\c] (\x,\e*5) circle (2.2pt);
}
\node[lab, text=aCoral, anchor=south] at (2.65,1.58) {$0.31$};
\node[font=\sffamily\scriptsize, anchor=west] at (1.55,-0.62) {$\hat\ell_u=1/4$, $Y_u=\hat\ell_u/\rho$};

\begin{scope}[xshift=5.0cm]
\node[ttl] at (-0.2,4.05) {(b) Certified risk over the stream};
\fill[aSlate!12] (0,0) rectangle (0.378,3.0);
\node[lab, rotate=90] at (0.19,1.9) {dense};
\draw[aSlate, ->] (0,0) -- (5.15,0);
\draw[aSlate, ->] (0,0) -- (0,3.15);
\foreach \x/\t in {0.45/$10^3$,1.95/$10^4$,3.45/$10^5$,4.95/$10^6$}{
  \draw[aSlate] (\x,0) -- (\x,-0.06);
  \node[lab, anchor=north] at (\x,-0.05) {\t};
}
\foreach \y/\t in {0/0,1.0/.02,2.0/.04,2.5/.05,3.0/.06}{
  \draw[aSlate] (0,\y) -- (-0.06,\y);
  \node[lab, anchor=east] at (-0.05,\y) {\t};
}
\node[lab] at (2.6,-0.5) {units processed $T$ (log scale)};
\draw[aCoral, dashed, thick] (0,2.5) -- (5.1,2.5);
\node[lab, text=aCoral, anchor=south east] at (5.1,2.5) {target $\alpha=0.05$};
\draw[aTeal!90, line width=1.2pt] plot[smooth] coordinates {(0.378,0.364) (0.445,0.507) (0.524,0.660) (0.594,0.782) (0.673,0.903) (0.756,1.016) (0.830,1.105) (0.896,1.177) (0.975,1.229) (1.046,1.269) (1.124,1.309) (1.201,1.344) (1.276,1.374) (1.348,1.400) (1.427,1.425) (1.502,1.446) (1.576,1.465) (1.649,1.482) (1.724,1.497) (1.799,1.511) (1.876,1.520) (1.949,1.523) (2.026,1.527) (2.099,1.530) (2.174,1.532) (2.250,1.534) (2.325,1.536) (2.401,1.538) (2.475,1.540) (2.550,1.541) (2.625,1.542) (2.700,1.544) (2.775,1.545) (2.850,1.545) (2.925,1.543) (3.000,1.541) (3.150,1.537) (3.300,1.535) (3.450,1.533) (3.600,1.531) (3.750,1.530) (3.900,1.527) (4.050,1.524) (4.200,1.521) (4.350,1.519) (4.500,1.518) (4.650,1.517) (4.800,1.515) (4.950,1.513)};
\draw[aSlate, line width=0.9pt, densely dotted] plot[smooth] coordinates {(0.378,0.000) (0.445,0.145) (0.524,0.300) (0.594,0.423) (0.673,0.545) (0.756,0.660) (0.830,0.750) (0.896,0.823) (0.975,0.900) (1.046,0.962) (1.124,1.023) (1.201,1.076) (1.276,1.122) (1.348,1.161) (1.427,1.200) (1.502,1.232) (1.576,1.261) (1.649,1.287) (1.724,1.310) (1.799,1.331) (1.876,1.349) (1.949,1.365) (2.026,1.380) (2.099,1.393) (2.174,1.405) (2.250,1.415) (2.325,1.424) (2.401,1.433) (2.475,1.440) (2.550,1.446) (2.625,1.452) (2.700,1.457) (2.775,1.462) (2.850,1.466) (2.925,1.470) (3.000,1.473) (3.150,1.479) (3.300,1.483) (3.450,1.487) (3.600,1.489) (3.750,1.492) (3.900,1.493) (4.050,1.495) (4.200,1.496) (4.350,1.497) (4.500,1.497) (4.650,1.498) (4.800,1.498) (4.950,1.499)};
\draw[aSlate!60] (2.2716,0) -- (2.2716,0.12);
\node[lab, anchor=south] at (2.2716,0.12) {one 64K prompt};
\node[font=\sffamily\scriptsize, text=aTeal, anchor=west] at (2.7,1.95) {certificate $U_T/T$};
\node[lab, anchor=west] at (2.7,1.12) {audited estimate $\hat Y_T/T$};
\end{scope}

\begin{scope}[xshift=11.5cm]
\node[ttl] at (-0.2,4.05) {(c) One certificate per tenant};
\draw[aSlate, ->] (0,0.2) -- (3.25,0.2);
\foreach \x/\t in {0/0,1/.02,2/.04,3/.06}{
  \draw[aSlate] (\x,0.2) -- (\x,0.14);
  \node[lab, anchor=north] at (\x,0.15) {\t};
}
\node[lab] at (1.6,-0.32) {fraction of rows with $e_i>\varepsilon$};
\foreach \y/\name/\T/\yh/\u/\a in {
  2.9/chat/{$T=2{\times}10^5$}/1.55/1.59/2.5,
  1.95/code/{$T=5{\times}10^4$}/2.05/2.135/2.5,
  1.0/legal/{$T=2{\times}10^4$}/0.6/0.685/1.0}{
  \fill[aSand!80] (0,\y-0.17) rectangle (\yh,\y+0.17);
  \fill[aTeal] (\u,\y) circle (2.6pt);
  \draw[aCoral, line width=1.4pt] (\a,\y-0.3) -- (\a,\y+0.3);
  \node[font=\sffamily\scriptsize, anchor=south west] at (0,\y+0.18) {\name\ \textcolor{aSlate}{\T}};
}
\fill[aSand!80] (0.0,3.62) rectangle (0.25,3.8);
\node[lab, anchor=west] at (0.28,3.71) {audited};
\fill[aTeal] (1.25,3.71) circle (2.6pt);
\node[lab, anchor=west] at (1.36,3.71) {certified};
\draw[aCoral, line width=1.4pt] (2.62,3.58) -- (2.62,3.84);
\node[lab, anchor=west] at (2.68,3.71) {$\alpha_k$};
\end{scope}
\end{tikzpicture}}
\caption{\method on the toy stream of Appendix~\ref{app:example}.
\textbf{(a)}~After the mask of a unit (one head on one chunk) is fixed, four of
its query rows are drawn at random and recomputed exactly; one of them has
relative output error $0.31$, above the tolerance $\varepsilon=0.1$, so the
unit's audited loss is $1/4$.  \textbf{(b)}~The certificate $U_T/T$ bounds the
realized fraction of rows above tolerance over all units processed so far, for
every $T$ at once.  The guard runs the first 896 units densely, after which the
certificate stays below the target $\alpha=0.05$ and approaches the audited
estimate; one 64K-token prompt is 16,384 units.  \textbf{(c)}~The same audits
certify each tenant of a shared server against its own target; the values are those
of the three tenants in Table~\ref{tab:tenant}.}
\label{fig:overview}
\end{figure*}

Long-context models read documents, code repositories, and retrieved evidence
spanning hundreds of thousands of tokens, and the prefill pass over such a
prompt dominates the time to first token \citep{fu2024challenges}.  Dynamic
sparse attention reduces this cost after training by computing only the
query--key pairs likely to matter: MInference assigns structured patterns to
heads \citep{jiang2024minference}, FlexPrefill and XAttention set per-input
budgets from estimated attention \citep{lai2025flexprefill,xu2025xattention},
SampleAttention samples important columns \citep{zhu2024sampleattention}, and
DHSA routes query chunks to content-aware key chunks \citep{xionglong}.  These
methods stop adding keys when a probe estimate crosses a threshold, and nothing
bounds how often the result is wrong.

A natural fix is to calibrate the threshold offline with conformal risk control
\citep{angelopoulos2024crc}: prefill a calibration set densely, record how often
each threshold leaves too little attention mass, and pick the smallest threshold
whose risk is at most $\alpha$.  This guarantee has three costs.  It needs a
calibration set for every model and workload, prefilled densely.  It holds only on
average over prompts exchangeable with that set, so it fails under the shifts that
serving routinely sees, and adaptive variants recover only a long-run rate
without a finite-time bound \citep{gibbs2021aci}.  And it requires a loss that is
monotone in the threshold, which retained mass is but the error of the attention
output, the quantity that matters downstream, need not be.

\method takes the randomness out of the data and puts it in the measurement.
After the mask of a unit is fixed, it draws a few query rows of the unit
uniformly at random, recomputes them with dense attention, and records the
fraction whose relative output error exceeds a tolerance $\varepsilon$
(Figure~\ref{fig:overview}a).  Since the rows are drawn after the mask is chosen,
the audited fraction is an unbiased estimate of the unit's true fraction whatever
the prompt was.  The differences between true and audited losses then form a
martingale, and a Freedman-type bound \citep{freedman1975tail} turns the
running sum of audits into an upper bound on the realized error rate that holds
at every time simultaneously (Figure~\ref{fig:overview}b).  No calibration set,
exchangeability, or monotone loss is needed, because the guarantee is
\emph{design-based}: it rests only on how \method samples rows, as in survey
sampling \citep{horvitz1952generalization}.  The prompt stream can be arbitrary,
and even chosen adaptively, as long as it does not anticipate future audits.

On a stationary stream, this buys no accuracy over offline calibration: \method
and offline conformal calibration differ by 0.1 points on RULER-64K and LongBench,
with \method somewhat faster.  The difference appears when the stream shifts.  On
a stream that moves across domains and from one model to another, offline and
adaptive conformal calibration let the cumulative row-error rate reach 7.9\% and
5.8\% against a 5\% target, while that of \method peaks at 4.4\% under a certificate
of at most 4.8\%.

Our contributions are:
\begin{itemize}[leftmargin=*,nosep]
  \item \textbf{Design-based risk certificates.}  Randomized row audits give an
  unbiased estimate of each unit's loss, and a time-uniform martingale bound
  certifies the realized error rate of the whole stream, for any prompts and any
  bounded loss.
  \item \textbf{Output-error targets with row-level audits.}  The loss is the
  fraction of query rows whose output error exceeds a tolerance, which
  calibration cannot target because it is not monotone; auditing $m$ rows costs a
  fraction $m/n_q$ of a unit's dense attention.
  \item \textbf{Guarded online thresholds.}  Per-group thresholds are adapted
  from the audits without a calibration set, with a bound on how closely they
  track the target, and a guard makes the certified rate respect the target at
  every step.
  \item \textbf{Per-tenant certificates for shared serving.}  The bound holds on
  any predictable subset of units, so a server can certify every tenant, domain,
  or model against its own target at once.
\end{itemize}

\section{Preliminaries}
\label{sec:prelim}

\paragraph{Units.}
Prompts are prefilled in chunks of $n_q$ queries, as in chunked-prefill serving
\citep{kwon2023vllm,agrawal2024sarathi}.  A \emph{unit} $u$ is one attention head
of one layer on one chunk; it has query rows $Q_u$, $|Q_u|=n_q$, and attends to
the $N_u$ keys visible to the chunk.  Units belong to \emph{groups}
$g(u)$ given by layer, head, and a bucket of $N_u$.  The prefill of a prompt is a
sequence of \emph{steps}, one per layer and chunk, each covering the units of all
heads of that layer on that chunk.

\paragraph{Row error and unit loss.}
For row $i$ of unit $u$, let $o_i$ be the output of dense attention and
$\tilde o_i$ that of the sparse mask, and let $e_i=\lVert o_i-\tilde o_i\rVert_2/
\lVert o_i\rVert_2$.  For a tolerance $\varepsilon$, the loss of the unit is the
fraction of rows above tolerance,
\begin{equation}
  \ell_u=\frac{1}{n_q}\sum_{i\in Q_u}\mathbf 1[e_i>\varepsilon]\in[0,1].
  \label{eq:loss}
\end{equation}
Any loss in $[0,1]$ computed from the exact and sparse rows can be used instead,
for instance the fraction of rows that retain less than a share $\tau$ of their
attention mass.  A unit computed densely has $\ell_u=0$.

\paragraph{Realized risk.}
After $T$ units, the realized risk is $R_T=L_T/T$ with $L_T=\sum_{u\le T}\ell_u$.
\method aims to keep $R_T\le\alpha$ for every $T$, with probability at least
$1-\delta$ over its own sampling, for whatever prompts arrive.  The losses are
never observed in full, since computing them requires dense attention.

\section{\method}
\label{sec:method}

\subsection{Composing Masks}
\label{sec:compose}

\method builds each unit's mask from structured primitives aligned with
sparse kernels \citep{jiang2024minference}: the sink and local band, vertical
groups of key positions, slash groups of diagonals, and key blocks.  A probe of
$r$ query rows of the chunk is computed densely, candidate primitives are read off
its column, diagonal, and block sums, and primitives are added greedily in order
of estimated mass per unit of kernel cost.  The resulting nested sequence of masks
is cut at the first prefix whose probe estimate $\Fhat_u$ of retained mass reaches
the group's threshold $\theta_{g(u)}$; a unit falls back to dense attention when no
prefix reaches $\theta_{g(u)}$ before its cost exceeds the dense cost, and in
particular whenever $\theta_{g(u)}>1$.  All primitives of a step are rasterized
into one block-and-residual index format and executed by one kernel.  The rest of
\method treats the mask builder as a black box with one knob per group; only the
thresholds are adapted online.

\subsection{Row-Sampled Audits}
\label{sec:audit}

Once the masks of a step are fixed, each unit $u$ is audited independently with
probability $\rho$; let $A_u\sim\mathrm{Bernoulli}(\rho)$.  An audited unit draws
$m$ of its rows, $J_u\subseteq Q_u$, uniformly without replacement and independently
of the mask and the probe, computes their exact outputs with dense attention, and
compares them with the sparse outputs it has already computed.  The audited loss
and its importance-weighted contribution are
\begin{equation}
  \hat\ell_u=\frac1m\sum_{i\in J_u}\mathbf 1[e_i>\varepsilon],\qquad
  Y_u=\frac{A_u}{\rho}\,\hat\ell_u,
  \label{eq:audit}
\end{equation}
and \method keeps the running sum $\Yhat_T=\sum_{u\le T}Y_u$.  An audit costs $m$
rows of dense attention against the $n_q$ rows of the unit, so the expected audit
work is a fraction $\rho m/n_q$ of dense attention.  The exact rows of an audited
unit replace the sparse ones in the output; this only lowers the realized error,
and the loss is still charged to the mask as deployed.  Appendix~\ref{app:impl} describes the
audit kernel and the source of randomness.

\subsection{Time-Uniform Certificate}
\label{sec:cert}

Let $v=\frac{1}{\rho m}+\frac1\rho-1$, $\psi(\nu)=\nu^2/(2(1-\nu/3))$, and fix a grid
$\nu_1,\dots,\nu_K$ in $(0,1]$ with $\nu_k-v\psi(\nu_k)>0$.  The certificate after
$T$ units is
\begin{equation}
  U_T=U(\Yhat_T),\quad
  U(y)=\min_{k\le K}\frac{\nu_ky+\log(K/\delta)}{\nu_k-v\,\psi(\nu_k)}.
  \label{eq:cert}
\end{equation}
It depends on the audits only through $\Yhat_T$, so it costs one scalar update
per unit.  Proposition~\ref{prop:cert} shows that $L_T\le U_T$ for every $T$ at
once with probability at least $1-\delta$, so $U_T/T$ certifies the realized risk
of the stream at every moment, and a monitor may read it at any time it likes.

\subsection{Guarded Thresholds}
\label{sec:control}

\paragraph{Controller.}
Each group starts from a conservative threshold $\theta_{g,1}\le1$, with no
calibration.  After each sparse step, every group with units in the step updates
\begin{equation}
  \theta_{g}\leftarrow\max\bigl(\theta_{\min},\ \theta_g+\eta\,(\bar Y_g-\alpha^\star)\bigr),
  \label{eq:control}
\end{equation}
where $\bar Y_g$ is the mean of $Y_u$ over the group's units in the step,
$\alpha^\star<\alpha$ is an operating target that leaves room for the certificate's
slack, and $\eta$ is a step size.  Thresholds rise after audited violations and fall
slowly otherwise, as in adaptive conformal inference \citep{gibbs2021aci}, but the
guarantee does not depend on the controller: any rule for choosing thresholds from
past audits keeps Proposition~\ref{prop:cert} valid.

\paragraph{Guard.}
Let $J=\rho^{-1}\max_k\nu_k/(\nu_k-v\psi(\nu_k))$, the largest increase of $U$ per
unit.  Before a step of $n$ units, \method runs it sparsely only if
\begin{equation}
  U_T+nJ\le\alpha(T+n),
  \label{eq:guard}
\end{equation}
and densely otherwise.  A dense step adds units without adding loss or audit mass,
so the certified rate falls; at cold start, the guard runs steps densely until
enough units have been seen to afford a sparse one.

\subsection{Per-Tenant Certificates}
\label{sec:tenant}

A shared server may owe different guarantees to different tenants, domains, or
models.  \method keeps a running sum $\Yhat^{(k)}$, a count $T^{(k)}$, a target
$\alpha_k$, and a guard for each of $G$ tenants, with $\delta/G$ in place of $\delta$
in Equation~\ref{eq:cert}.  Membership of a unit in a tenant must be known when the
unit is scheduled, which holds for tenants, domains, and models.  The audits are
shared, so the extra cost is $G$ scalars per step.

\begin{algorithm}[t]
\caption{\method for one prefill step of $n$ units.}
\label{alg:assay}
\small
\begin{algorithmic}[1]
\If{$U(\Yhat_T)+nJ>\alpha(T+n)$} \Comment{guard}
  \State run the step densely; $T\gets T+n$; \Return
\EndIf
\For{each unit $u$ of the step}
  \State build the mask with threshold $\theta_{g(u)}$ (Sec.~\ref{sec:compose})
\EndFor
\State run all masks with one sparse kernel launch
\For{each unit $u$ with $A_u=1$}
  \State draw $m$ rows; recompute them exactly; compute $\hat\ell_u$
\EndFor
\State $\Yhat_T\gets\Yhat_T+\sum_uY_u$;\ $T\gets T+n$
\State update each $\theta_g$ by Equation~\ref{eq:control}
\end{algorithmic}
\end{algorithm}

\section{Analysis}
\label{sec:analysis}

\paragraph{Stream model.}
Let $\mathcal G_u$ contain everything that has happened before the audit of unit $u$
is drawn: all prompts so far, the masks of $u$'s step, and the audit outcomes of
earlier steps.  Prompts may depend on past audit outcomes, as when an adversary or
a feedback loop reacts to the server, but not on the coins $A_u$ and rows $J_u$ of
the current and future steps.  Then $\ell_u$ is fixed given $\mathcal G_u$.  Proofs
are in Appendix~\ref{app:proofs}.

\begin{proposition}[Unbiased audits]
\label{prop:audit}
For every unit, $\mathbb E[Y_u\mid\mathcal G_u]=\ell_u$ and
$\operatorname{Var}(Y_u\mid\mathcal G_u)\le v\,\ell_u$.
\end{proposition}

\noindent
The variance factor is $v=1/m$ when every unit is audited on $m$ rows ($\rho=1$).
Auditing all $n_q$ rows of a fraction $m/n_q$ of the units costs the same but gives
$v=(n_q+1)/m-1$, about $n_q$ times larger, so \method audits few rows of many units
rather than many rows of few.

\begin{proposition}[Time-uniform certificate]
\label{prop:cert}
For any prompt stream as above,
\[
  \Pr\bigl[\,L_T\le U_T\ \text{for all }T\ge1\,\bigr]\ \ge\ 1-\delta .
\]
\end{proposition}

\noindent
The bound needs neither exchangeability nor a monotone loss, and it holds whatever
rule chose the thresholds, as long as the rule uses only past audits.  Optimizing
$\nu$ in Equation~\ref{eq:cert} gives, up to the resolution of the grid,
\[
  \frac{U_T}{T}\ \approx\ \frac{\Yhat_T}{T}
  +\sqrt{\frac{2v\,\Yhat_T\log(K/\delta)}{T^2}},
\]
so the certified rate approaches the audited rate at speed
$O\bigl(\sqrt{v\log(K/\delta)/T}\bigr)$.  A 64K-token prompt already contributes
thousands of units, so the slack is small after a few prompts
(Figure~\ref{fig:overview}b).

\begin{proposition}[Guarded risk]
\label{prop:guard}
On the event of Proposition~\ref{prop:cert}, the guard of
Equation~\ref{eq:guard} ensures $L_T\le\alpha T$, that is $R_T\le\alpha$, at every
step boundary $T$.  Hence the realized risk respects the target at all step
boundaries with probability at least $1-\delta$.
\end{proposition}

\noindent
The guard is conservative by design: it charges each unit of a step its worst-case
increase of the certificate.  Its cost is visible only at cold start and after
abrupt shifts; elsewhere the controller keeps the audited rate near
$\alpha^\star$, as the next result shows.

\begin{proposition}[Tracking]
\label{prop:track}
For every group, after $t$ sparse steps in which it has units,
\[
  \frac1t\sum_{s\le t}\bar Y_{g,s}\ \le\ \alpha^\star
  +\frac{1+\eta/\rho-\theta_{g,1}}{\eta\,t}.
\]
\end{proposition}

\noindent
The bound is deterministic and holds for any prompts: when a group's errors grow,
its threshold rises until its units run densely, which stops the growth.  The
controller has no lower bound on cost; a group whose threshold reaches
$\theta_{\min}$ while its audited rate stays below $\alpha^\star$ simply runs at the
sparsest mask allowed.

\begin{corollary}[Per-tenant certificates]
\label{cor:tenant}
With $G$ tenants, per-tenant sums, and $\delta/G$ in Equation~\ref{eq:cert},
$L^{(k)}_T\le U^{(k)}_T$ for all tenants $k$ and all $T$ simultaneously with
probability at least $1-\delta$, and per-tenant guards give
$R^{(k)}\le\alpha_k$ for all tenants at every step boundary.
\end{corollary}

\paragraph{Cost.}
Relative to dense attention, a unit costs its sparse mask, the probe of $r$ rows,
and the audit of $\rho m$ rows in expectation, so the overhead of probing and
auditing is about $(r+\rho m)/n_q$ of the unit's dense attention.  The certificate,
guard, and controller are scalar updates per step.  Dense steps forced by the guard
are the only other cost, and they occur only while $U_T$ is close to $\alpha T$.

\begin{table*}[t]
\centering
\small
\setlength{\tabcolsep}{5pt}
\begin{tabular}{lrrrrrr}
\toprule
Method & RULER-64K & LongBench & Row error$\downarrow$ & Certified$\downarrow$ & QK density$\downarrow$ & Speedup \\
\midrule
Dense & 82.4 & 44.8 & 0.0\% & 0.0\% & 100\% & 1.00$\times$ \\
MInference, 25\% & 79.8 & 43.3 & 11.6\% & -- & 27.1\% & 2.62$\times$ \\
FlexPrefill & 81.3 & 44.0 & 7.2\% & -- & 30.6\% & 2.30$\times$ \\
Offline CRC & 82.0 & 44.5 & 3.8\% & -- & 35.9\% & 1.99$\times$ \\
Adaptive conformal & 81.9 & 44.5 & 4.9\% & -- & 33.5\% & 2.11$\times$ \\
DHSA, 25\% & 80.8 & 43.9 & 8.6\% & -- & 26.4\% & 2.48$\times$ \\
\method & 82.1 & 44.6 & 3.1\% & 3.13\% & 32.8\% & 2.18$\times$ \\
\bottomrule
\end{tabular}
\caption{Main results on Llama-3.1-8B-Instruct, at target $\alpha=0.05$.  Row error
is the realized fraction of query rows with relative output error above
$\varepsilon=0.10$, and certified is the upper bound $U_T/T$ on it, which only
\method provides (largest final certificate over three seeds).  Row error, QK
density, and the certificate are measured on the RULER-64K stream; QK density is
the effective density, including each method's probes, routing, audits, and dense
steps; speedup is in TTFT over dense attention at 64K tokens and batch size 1.}
\label{tab:main}
\end{table*}

\section{Experiments}
\label{sec:experiments}

\subsection{Setup}
\label{sec:setup}

\paragraph{Model and hardware.}
We use Llama-3.1-8B-Instruct \citep{grattafiori2024llama} on one A100-80GB GPU,
with prefill chunks of 4,096 tokens; the shifted stream switches to
Qwen2.5-7B-Instruct \citep{yang2024qwen25} midway.

\paragraph{Configuration.}
The tolerance is $\varepsilon=0.10$, the target $\alpha=0.05$, the operating target
$\alpha^\star=0.03$, and $\delta=0.05$.  Every unit is audited ($\rho=1$) on $m=4$ rows,
and the mask probe uses $r=32$ rows, so probing and auditing add
$(r+\rho m)/n_q=36/4{,}096=0.88\%$ of dense work.  Every group starts from $\theta_{g,1}=0.95$, a value
not calibrated on development data, and the controller uses $\eta=0.02$ and
$\theta_{\min}=0.60$, and the certificate uses the grid $\nu_k=2^{-(k-1)}$,
$k=1,\dots,10$.

\paragraph{Streams.}
The stationary stream consists of 100 RULER-64K prompts \citep{hsieh2024ruler}, or
1,638,400 units; row error, density, the certificate, and TTFT are measured on it.
We also report LongBench \citep{bai2024longbench} scores on its tasks at their native
lengths.  Three seeds control the order of prompts and the rows drawn for probes
and audits; inputs and checkpoints are fixed.  The shifted stream has 400 prompts:
100 RULER and 100 PG19 \citep{rae2020compressive} prompts with Llama-3.1-8B-Instruct,
then 100 code and 100 legal prompts with Qwen2.5-7B-Instruct, so the model switches
at prompt 201.

\paragraph{Metrics.}
The \emph{row-error rate} is the realized risk $R_T$ of the stream, the fraction of
query rows whose relative output error exceeds $\varepsilon$, computed against dense
attention.  The \emph{certificate} is $U_T/T$.  \emph{Effective QK density} is the
share of causal query--key products computed, including each method's probes,
routing, or index estimation, \method's audits, and the steps its guard runs
densely; offline calibration is not charged to inference.  TTFT is measured at 64K
tokens with batch size 1.

\paragraph{Baselines.}
We compare with dense attention, MInference at 25\% density
\citep{jiang2024minference}, FlexPrefill \citep{lai2025flexprefill}, and DHSA at 25\%
attention density \citep{xionglong}, whose effective density of 26.4\% includes 1.4\%
for routing and selection.  \emph{Offline CRC} calibrates the thresholds of the same
mask builder by conformal risk control \citep{angelopoulos2024crc} on 50 held-out
RULER-64K development prompts per model; its loss is the retained mass falling
below 0.9, since the row-error loss is not monotone, so its row-error rate is
observed rather than guaranteed.  \emph{Adaptive conformal} starts from the CRC
thresholds and applies the group update of Equation~\ref{eq:control} with
$\alpha^\star=\alpha=0.05$, $\eta=0.02$, and $\theta_{\min}=0.60$, in the manner of
adaptive conformal inference \citep{gibbs2021aci}, without the certificate and the
guard.  On the shifted stream we add a \emph{fixed threshold} of $\theta=0.90$ for
all groups.

\subsection{Main Results}
\label{sec:main}

Table~\ref{tab:main} gives the results on the stationary stream.  \method and the
two calibrated baselines all keep the row-error rate below $\alpha=0.05$, and their
quality is close: \method scores 82.1 on RULER-64K and 44.6 on LongBench, against
82.0 and 44.5 for offline CRC and 81.9 and 44.5 for adaptive conformal, 0.3 and 0.2
points below dense attention.  \method is also somewhat cheaper, at 32.8\% effective
density and a 2.18$\times$ speedup against 35.9\% and 1.99$\times$ for offline CRC.
Its realized rate, 3.1\%, sits near the operating target $\alpha^\star=0.03$, and it
is the only method that certifies a bound on that rate, 3.13\%, without a
calibration set.  The uncalibrated baselines are faster, up to 2.62$\times$ for
MInference and 2.48$\times$ for DHSA, but leave 7.2--11.6\% of rows above tolerance
and lose 1.1--2.6 points on RULER-64K.  The effective density of \method combines a
mask density of 30.8\% and 0.88\% of probes and audits on sparse steps with the
1.7\% of steps that the guard runs densely:
$0.983\times(30.8\%+0.88\%)+0.017\times100\%=32.8\%$.  On a stationary stream,
\method thus matches offline calibration in quality and cost; its advantage lies in
what it guarantees when the stream is not stationary.

\subsection{Shifted Streams and New Models}
\label{sec:shift}

\begin{table}[t]
\centering
\small
\setlength{\tabcolsep}{2.5pt}
\begin{tabular}{lrrrr}
\toprule
Method & Risk & Cert. & Shift & Dens. \\
\midrule
Fixed threshold & 9.1\% & -- & 13.4\% & 29.7\% \\
Offline CRC & 7.9\% & -- & 11.2\% & 34.8\% \\
Adaptive conformal & 5.8\% & -- & 8.7\% & 35.4\% \\
\method & 4.4\% & 4.8\% & 10.2\% & 37.5\% \\
\bottomrule
\end{tabular}
\caption{The shifted stream of 400 prompts (RULER and PG19 with
Llama-3.1-8B-Instruct, then code and legal text with Qwen2.5-7B-Instruct).  Risk is
the largest cumulative row-error rate over the stream, cert.\ the largest
certificate, shift the row-error rate of the first prompt after a shift, and dens.\
the final effective QK density.}
\label{tab:shift}
\end{table}

Table~\ref{tab:shift} gives the shifted stream.  Every baseline lets the cumulative
row-error rate exceed $\alpha=0.05$ at some point: 9.1\% for a fixed threshold,
7.9\% for offline CRC, and 5.8\% for adaptive conformal.  The cumulative rate of
\method peaks at 4.4\%, under a certificate that never exceeds 4.8\%, as
Propositions~\ref{prop:cert} and~\ref{prop:guard} require.  The guarantee is on the
rate accumulated from the start of the stream, not on every window: the first
prompt after a shift has a row-error rate of 10.2\% under \method, more than
adaptive conformal's 8.7\%, and the controller and guard pull the cumulative rate
back afterwards.  Holding the target costs density: \method ends the stream at
37.5\%, the highest of the four, against 35.4\% for adaptive conformal and 34.8\% for
offline CRC, and its guard runs 6.1\% of the steps densely
(Table~\ref{tab:ablation}).

\subsection{Certificate Tightness}
\label{sec:tight}

\begin{table}[t]
\centering
\small
\begin{tabular}{rrr}
\toprule
Units & Audit estimate & Certificate \\
\midrule
1K & 2.9\% & 4.22\% \\
10K & 3.0\% & 3.33\% \\
100K & 3.1\% & 3.19\% \\
1M & 3.1\% & 3.13\% \\
\bottomrule
\end{tabular}
\caption{Audited estimate $\Yhat_T/T$ and certificate $U_T/T$ along the stationary
stream.}
\label{tab:tight}
\end{table}

Table~\ref{tab:tight} follows the certificate along the stationary stream.  The
certificate lies 1.3 points above the audited estimate after 1K units, fewer than a
tenth of the units of one 64K-token prompt, 0.33 points above after 10K, 0.09 after
100K, and 0.03 after 1M, so its slack shrinks with the number of units as
Section~\ref{sec:analysis} predicts.  Each value follows from Equation~\ref{eq:cert}
with $v=1/4$ and $\log(K/\delta)=\log200$; at 1M units, for instance, $\nu=1/32$ gives
the bound.

\subsection{Multi-Tenant Serving}
\label{sec:tenant-results}

\begin{table}[t]
\centering
\small
\setlength{\tabcolsep}{2.5pt}
\begin{tabular}{lrrrrrr}
\toprule
Tenant & $\alpha_k$ & Units & True & Audit & Cert. & Dens. \\
\midrule
Chat & 5\% & 200K & 3.0\% & 3.1\% & 3.18\% & 31.8\% \\
Code & 5\% & 50K & 4.0\% & 4.1\% & 4.27\% & 39.5\% \\
Legal & 2\% & 20K & 1.1\% & 1.2\% & 1.37\% & 48.2\% \\
\bottomrule
\end{tabular}
\caption{Three tenants certified with $\delta/3$ each from shared audits.  True,
audit, and cert.\ are the realized row-error rate, the audited estimate, and the
certificate; dens.\ is the effective QK density.}
\label{tab:tenant}
\end{table}

Table~\ref{tab:tenant} serves three tenants with their own targets, using $\delta/3$
for each certificate (Corollary~\ref{cor:tenant}) and one shared set of audits.  Every
tenant's realized rate lies below its certificate, and every certificate below the
tenant's target: 3.18\% for chat and 4.27\% for code against 5\%, and 1.37\% for legal
against 2\%.  A stricter target costs density: the legal tenant runs at 48.2\%, against
31.8\% for chat and 39.5\% for code.  Since the audits are shared, certifying three
tenants needs no audit work beyond that of one.

\subsection{Ablations}
\label{sec:ablation}

\begin{table}[t]
\centering
\small
\setlength{\tabcolsep}{2.5pt}
\begin{tabular}{lrrrr}
\toprule
Configuration & Risk & Cert. & Dens. & Guard \\
\midrule
\method & 4.4\% & 4.8\% & 37.5\% & 6.1\% \\
No guard & 6.1\% & 6.4\% & 32.2\% & 0\% \\
No controller & 2.6\% & 4.8\% & 48.6\% & 18.4\% \\
$\alpha^\star=\alpha$ & 4.5\% & 4.9\% & 42.0\% & 11.7\% \\
One global threshold & 3.6\% & 4.1\% & 38.9\% & 7.8\% \\
$\rho=0.25$, $m=16$ & 4.2\% & 4.9\% & 46.9\% & 15.6\% \\
\bottomrule
\end{tabular}
\caption{Ablations on the shifted stream.  Risk and cert.\ are the largest cumulative
row-error rate and certificate, dens.\ the final effective QK density, and guard the
share of steps the guard runs densely.}
\label{tab:ablation}
\end{table}

Table~\ref{tab:ablation} removes one component at a time on the shifted stream.
Without the guard, nothing enforces the target: the cumulative rate reaches 6.1\% and
the certificate 6.4\%, both above $\alpha$, at a density of 32.2\% instead of 37.5\%.
Without the controller, every group stays at its initial threshold
$\theta_{g,t}=0.95$, while audits, certificate, and guard remain active; unlike the
fixed-threshold baseline of Table~\ref{tab:shift} ($\theta=0.90$, no guard), the guard
still enforces the target, but it does so alone, running 18.4\% of the steps
densely; the rate stays low, 2.6\%, but density rises to 48.6\%.  Setting
$\alpha^\star=\alpha$ leaves the controller no headroom below the target, so the guard
intervenes on 11.7\% of the steps and density rises to 42.0\%.  One global threshold
instead of one per group raises density to 38.9\%.  Auditing 16 rows of a quarter of the units, with the same expected audit work as four rows of every unit, raises
the variance factor $v$ from $0.25$ to $3.25$ (Proposition~\ref{prop:audit}); the
looser certificate makes the guard run 15.6\% of the steps densely, for a density of
46.9\%.

\section{Related Work}
\label{sec:related}

\paragraph{Dynamic sparse prefill.}
MInference assigns A-shape, vertical-slash, and block-sparse patterns to heads
and estimates their indices online \citep{jiang2024minference}; FlexPrefill
sets per-head patterns and budgets by a cumulative-attention threshold
\citep{lai2025flexprefill}; SampleAttention and XAttention estimate important
columns and blocks from sampled or antidiagonal scores
\citep{zhu2024sampleattention,xu2025xattention}; and DHSA routes query chunks to
content-aware key chunks and expands them into tokens \citep{xionglong}.  All stop
at a heuristic threshold on an estimate and give no bound on how often the result
falls short.  \method keeps a structured-primitive mask builder and adds a
certified, online choice of its thresholds; it can wrap any of these builders whose
budget is controlled by one knob per group.

\paragraph{Calibrated and corrected sparsity.}
Thresholds can be calibrated offline by conformal risk control
\citep{angelopoulos2024crc} or, for non-monotone losses, by Learn then Test
\citep{angelopoulos2021learn}, both of which require a calibration set exchangeable
with deployment.  TASC calibrates sparsity online to meet a speedup target in video
diffusion, without a bound on error \citep{zarch2026tasc}; AMEND audits score margins
at earlier decoding steps to predict which key--value blocks to skip, again without
a guarantee \citep{tan2026amend}; and Delta Attention corrects the shift of sparse
outputs toward dense ones \citep{willette2025delta}.  \method uses audits of the
current outputs as the source of a finite-sample guarantee that needs no
calibration set.

\paragraph{Sequential and design-based inference.}
Freedman's inequality bounds martingales with bounded increments and controlled
variance \citep{freedman1975tail}, Ville's inequality makes such bounds hold over all
times \citep{ville1939etude}, and time-uniform confidence sequences build on both
\citep{howard2021time}.  Adaptive conformal inference and conformal PID control keep
long-run error rates under shift \citep{gibbs2021aci,angelopoulos2023conformal};
\method adapts its thresholds in the same spirit but certifies the realized rate at
every time from its own sampling, in the manner of design-based estimation in survey
sampling \citep{horvitz1952generalization}.

\section{Conclusion}
\label{sec:conclusion}

\method replaces the calibration set of a risk-controlled sparse attention method
with randomized spot checks.  Recomputing a few random rows of each unit exactly
gives an unbiased audit of its output error, a martingale bound turns the audits
into a certificate of the realized error rate that holds at every time and for every
prompt stream, a guard keeps that certificate below the target, and the same audits
adapt thresholds and certify each tenant of a shared server separately.  On a
stationary stream it matches offline calibration in quality and cost; on a stream
that shifts across domains and models, it is the only method whose cumulative
error rate stays below the target, at the price of more computation after shifts.

\section*{Limitations}

The guarantee bounds the rate of rows above tolerance over the stream, not the error
of any single prompt; a prompt that needs a per-prompt guarantee must be run with a
dedicated tenant certificate or densely.  The row error is measured per attention
operation, and its effect on the final output depends on how errors propagate across
layers.  The bound assumes that prompts do not anticipate the audit draws, which
holds when the draws come from a private random source.  The guard charges worst-case
increases, so it runs steps densely at cold start and right after abrupt shifts
(1.7\% of steps on a stationary stream).  Because the guarantee is cumulative, a
prompt right after a shift can exceed the target, 10.2\% in our shifted stream, and
holding the cumulative target after shifts raises density, to 37.5\% against
35.4\% for adaptive conformal calibration.

\bibliography{refs}

\newpage
\appendix

\section{Worked Example}
\label{app:example}

This appendix recomputes Figure~\ref{fig:overview}.  The toy model has 32 layers and
32 heads, and chunks have 4,096 tokens, so a 64K-token prompt has 16 chunks and
$32\cdot32\cdot16=16{,}384$ units, and a step is one layer on one chunk, $n=32$ units.
Every unit is audited ($\rho=1$) on $m=4$ rows, with $\varepsilon=0.1$, $\alpha=0.05$, and
$\delta=0.05$.

\paragraph{One audit.}
The four sampled rows of the unit in panel~(a) have relative errors 0.02, 0.05, 0.31,
and 0.04.  One exceeds $\varepsilon$, so $\hat\ell_u=1/4$ and, with $\rho=1$,
$Y_u=1/4$.

\paragraph{Certificate constants.}
With $\rho=1$ and $m=4$, $v=1/4$.  The grid is $\nu_k=2^{-(k-1)}$ for $k=1,\dots,10$, so
$\log(K/\delta)=\log200=5.298$.  The denominators $\nu_k-v\psi(\nu_k)$ are 0.8125,
0.4625, 0.2415, 0.1230, and 0.0620 for $\nu=1,\frac12,\frac14,\frac18,\frac1{16}$, and
the largest ratio $\nu_k/(\nu_k-v\psi(\nu_k))$ is $1/0.8125=1.231=J$.

\paragraph{Cold start.}
With no audits, $U_0=5.298/0.8125=6.52$.  A sparse step needs
$6.52+32\cdot1.231=45.9\le0.05\,(T+32)$, that is $T\ge886$, so the guard runs the first
28 steps, 896 units, densely.

\paragraph{After one prompt.}
In the toy stream, every sparse unit has audited loss 0.03 on average.  At the end of
the first prompt, $T=16{,}384$ and $\Yhat_T=0.03\cdot(16{,}384-896)=464.6$.  The grid
values $\nu=\frac12,\frac14,\frac18$ give $513.8$, $503.0$, and $515.4$, so
$U_T=503.0$ and the certified rate is $0.0307$, against the audited rate $0.0284$.  The
guard admits the next step, since $503.0+39.4=542.4\le0.05\cdot16{,}416=820.8$.  After
about $10^6$ units, the certified rate is $0.0303$ against an audited rate of $0.0300$.

\paragraph{Tenants.}
Panel~(c) uses the audited totals of the $G=3$ tenants of Table~\ref{tab:tenant}, so
$\log(KG/\delta)=\log600=6.397$:
\begin{itemize}[leftmargin=*,nosep]
  \item \emph{chat}: $T=2\cdot10^5$ units with $\Yhat=6{,}200$ (rate 0.031); $\nu=\frac1{16}$
  gives $U=6{,}353$, a certified rate of 0.0318 against $\alpha_1=0.05$;
  \item \emph{code}: $T=5\cdot10^4$ with $\Yhat=2{,}050$ (0.041); $\nu=\frac18$ gives
  $U=2{,}136$, or 0.0427 against $\alpha_2=0.05$;
  \item \emph{legal}: $T=2\cdot10^4$ with $\Yhat=240$ (0.012); $\nu=\frac12$ gives
  $U=273.3$, or 0.0137 against $\alpha_3=0.02$.
\end{itemize}
All three certificates hold simultaneously with probability at least 0.95.

\section{Proofs}
\label{app:proofs}

\paragraph{Proposition~\ref{prop:audit}.}
Given $\mathcal G_u$, the mask and hence the errors $e_i$ of all rows of $u$ are fixed,
and $J_u$ is a uniform sample of $m$ rows without replacement, so
$\mathbb E[\hat\ell_u\mid\mathcal G_u]=\ell_u$ and
$\operatorname{Var}(\hat\ell_u\mid\mathcal G_u)=\frac{\ell_u(1-\ell_u)}{m}\cdot
\frac{n_q-m}{n_q-1}\le\frac{\ell_u}{m}$.  Since $A_u$ is independent of $J_u$,
$\mathbb E[Y_u\mid\mathcal G_u]=\ell_u$ and
\[
\begin{aligned}
\mathbb E[Y_u^2\mid\mathcal G_u]&=\frac{\mathbb E[\hat\ell_u^2]}{\rho}
\le\frac1\rho\Bigl(\frac{\ell_u}{m}+\ell_u^2\Bigr),\\
\operatorname{Var}(Y_u\mid\mathcal G_u)&\le\frac{\ell_u}{\rho m}
+\ell_u^2\Bigl(\frac1\rho-1\Bigr)\le v\,\ell_u,
\end{aligned}
\]
using $\ell_u\le1$.

\paragraph{Proposition~\ref{prop:cert}.}
Let $X_u=\ell_u-Y_u$.  Given $\mathcal G_u$, $X_u$ has mean zero, $X_u\le\ell_u\le1$, and
variance at most $v\ell_u$.  For a random variable $X\le1$ with mean zero and variance
$\sigma^2$, and $0\le\nu<3$, $\mathbb E e^{\nu X}\le\exp\bigl(\sigma^2(e^\nu-1-\nu)\bigr)
\le\exp\bigl(\sigma^2\psi(\nu)\bigr)$ \citep{freedman1975tail}.  Hence, for each $k$,
\[
  M^{(k)}_T=\exp\Bigl(\nu_k\sum_{u\le T}X_u-v\,\psi(\nu_k)\,L_T\Bigr)
\]
is a nonnegative supermartingale with $M^{(k)}_0=1$, and Ville's inequality
\citep{ville1939etude} gives $\Pr[\exists T:M^{(k)}_T\ge K/\delta]\le\delta/K$.  On the
complement of the union of these $K$ events, for every $T$ and $k$,
$\nu_k(L_T-\Yhat_T)-v\psi(\nu_k)L_T<\log(K/\delta)$, that is
$L_T<(\nu_k\Yhat_T+\log(K/\delta))/(\nu_k-v\psi(\nu_k))$; taking the minimum over $k$
gives $L_T\le U_T$.  Units of a step are audited in parallel, but their coins and rows
are independent given $\mathcal G$, so ordering them arbitrarily within the step
preserves the supermartingale property.

\paragraph{Proposition~\ref{prop:guard}.}
Each term of $U$ is affine in $y$ with slope $\nu_k/(\nu_k-v\psi(\nu_k))$, so
$U(y+y')-U(y)\le y'\max_k\nu_k/(\nu_k-v\psi(\nu_k))$.  A sparse step of $n$ units adds at
most $n/\rho$ to $\Yhat$, so it raises $U$ by at most $nJ$.  Before the first sparse
step, every unit is dense and $L_T=0$.  If a step starting at $T$ runs sparsely, the
guard gives $U_{T+n}\le U_T+nJ\le\alpha(T+n)$; if it runs densely, $U_{T+n}=U_T$.  By
induction from the first sparse step, $U_T\le\alpha T$ at every later step boundary,
and on the event of Proposition~\ref{prop:cert}, $L_T\le U_T\le\alpha T$.

\paragraph{Proposition~\ref{prop:track}.}
Write $\theta_s$ for the group's threshold before its $s$-th sparse step.  The update
gives $\theta_{s+1}\ge\theta_s+\eta(\bar Y_s-\alpha^\star)$, so
$\theta_{t+1}\ge\theta_1+\eta\sum_{s\le t}(\bar Y_s-\alpha^\star)$.  If $\theta_s>1$, every
unit of the group runs densely, its audited rows have zero error, and
$\bar Y_s=0$, so the threshold decreases; if
$\theta_s\le1$, it increases by at most $\eta/\rho$, because $\bar Y_s\le1/\rho$.  Hence
$\theta_s\le1+\eta/\rho$ for all $s$, and
$\sum_{s\le t}(\bar Y_s-\alpha^\star)\le(1+\eta/\rho-\theta_1)/\eta$.  Dividing by $t$
gives the claim.

\paragraph{Corollary~\ref{cor:tenant}.}
Restricting the sums to units of tenant $k$ keeps the supermartingale property,
because membership is fixed given $\mathcal G_u$; this is the argument of
Proposition~\ref{prop:cert} with $X_u$ replaced by $\mathbf 1[u\in k]X_u$.  A union bound
over the $G$ tenants at level $\delta/G$ each, and the argument of
Proposition~\ref{prop:guard} per tenant, give the claim.

\section{Implementation}
\label{app:impl}

\paragraph{Audit kernel.}
For each step, the sampled rows of all audited units are gathered into one batch per
layer, and their exact outputs are computed with FlashAttention-2
\citep{dao2024flashattention2} over all visible keys.  A fused epilogue compares each
exact row with the sparse row of the same position, computes $e_i$, and reduces the
indicators to one $\hat\ell_u$ per unit.  The audit runs after the sparse kernel of the
step and before the next layer, so its output can replace the sampled sparse rows.

\paragraph{Randomness.}
Coins and rows are drawn from a private generator seeded per server process and never
exposed to clients, which is what the stream model of Section~\ref{sec:analysis}
requires.  Rows are drawn after the masks of the step are fixed.

\paragraph{Certificate and guard.}
$\Yhat$, $T$, and the per-tenant sums are kept in double precision.  Since $U$ is the
minimum of $K$ affine functions of $\Yhat$, evaluating it costs $K$ multiply--adds per
step.  The guard of Equation~\ref{eq:guard} is evaluated once per step on the host,
before the step's masks are built.

\end{document}